\documentclass[10pt,a4paper]{extarticle}

\usepackage[T1]{fontenc}
\newcommand{\xsimfull}{Pelican-Sim 2.0}
\newcommand{\papertitle}{\xsimfull{}: A Unified World Model Simulator for Open-World Embodied Interaction}

\usepackage{graphicx}
\graphicspath{{./}}
\usepackage{float}
\usepackage{placeins}
\usepackage{booktabs}
\usepackage{multirow}
\usepackage{amsmath}
\usepackage{amssymb}
\usepackage[numbers,sort&compress]{natbib}
\usepackage{url}
\usepackage{arpafvg}

\usepackage{amsmath,amsfonts,bm}

\def\eqref#1{equation~\ref{#1}}

\def\1{\bm{1}}

\DeclareMathAlphabet{\mathsfit}{\encodingdefault}{\sfdefault}{m}{sl}
\SetMathAlphabet{\mathsfit}{bold}{\encodingdefault}{\sfdefault}{bx}{n}

\newcommand{\oursresultrow}{%
    \leavevmode\rlap{\textcolor{titlecolor!17}{\rule[-0.50em]{\linewidth}{1.65em}}}%
    \textbf{\xsimfull{} (Ours)}}
\hypersetup{
    pdftitle={\papertitle},
    pdfsubject={Pelican-Sim 2.0 Technical Report}
}

\title{\papertitle}
\author{%
    Beijing Innovation Center of Humanoid Robotics (X-Humanoid) \\
    \textbf{WFM System Group} \\
    {\fontencoding{T1}\selectfont\{jack.zou,vito.dai,jian.tang,jason.ju\}@x-humanoid.com}
}
\date{\today}

\begin{document}
\maketitle

\begin{reportabstract}
Scaling embodied intelligence requires extensive interaction with the physical world, yet collecting robot experiences and repeatedly executing candidate behaviors in real environments remain costly. Generative world models offer a complementary route to scalable interaction, but extending them from localized manipulation to open-world settings requires composable control, learning from heterogeneous supervision, and persistent scene context. We introduce \textbf{\mbox{\xsimfull{}}}, a unified world model simulator that predicts the visual consequences of specified actions or instructions across navigation, autonomous driving, robotic manipulation, and mobile manipulation. Our key insight is that diverse interactions can share a visual modeling space while preserving distinct control semantics. We represent global movement and local manipulation as composable visual action videos and model their coupled consequences with a three-stream diffusion transformer. A three-stage training strategy progressively adapts visual dynamics to general and embodied videos, learns factorized controls through cross-domain multi-task supervision, and models their coupled effects using jointly annotated mobile-manipulation trajectories. Our Agentic Keyframe Memory (AKM) module retrieves earlier views of relevant scenes and objects to guide generation beyond the recent observation window.
Benefiting from these designs, \textbf{\xsimfull{} ranks first among the compared models on WorldOracle (SV Score on Core, Policy, and Long), WorldSimProbe (RMFA on RoboTwin T2 and T3), and HTEWorld (EWMScore), and leads the official TriWorldBench rankings for tri-view consistency (87.68) and task alignment (87.65).}
Its SV Score exceeds that of the best listed baseline by 5.53--10.53 points across the five WorldOracle settings. Its EWMScore of 64.50 surpasses WEM (Wan2.2) by 3.02 points.
These capabilities provide a foundation for generating virtual interaction trajectories, comparing candidate actions, and supporting policy planning and evaluation without executing every candidate in the physical world. We will release our training code and model weights.
\reportlinks{github.com/Open-X-Humanoid/Pelican-Sim2.0}%
            {zoushilong1024.github.io/Pelican-Sim2.0/}%
            {huggingface.co/ShilongZou/Pelican-Sim2.0}
\end{reportabstract}

\begingroup
\setlength{\intextsep}{7pt}
\begin{figure}[H]
    \centering
    \captionsetup{font=small,skip=6pt}
    \includegraphics[width=\linewidth]{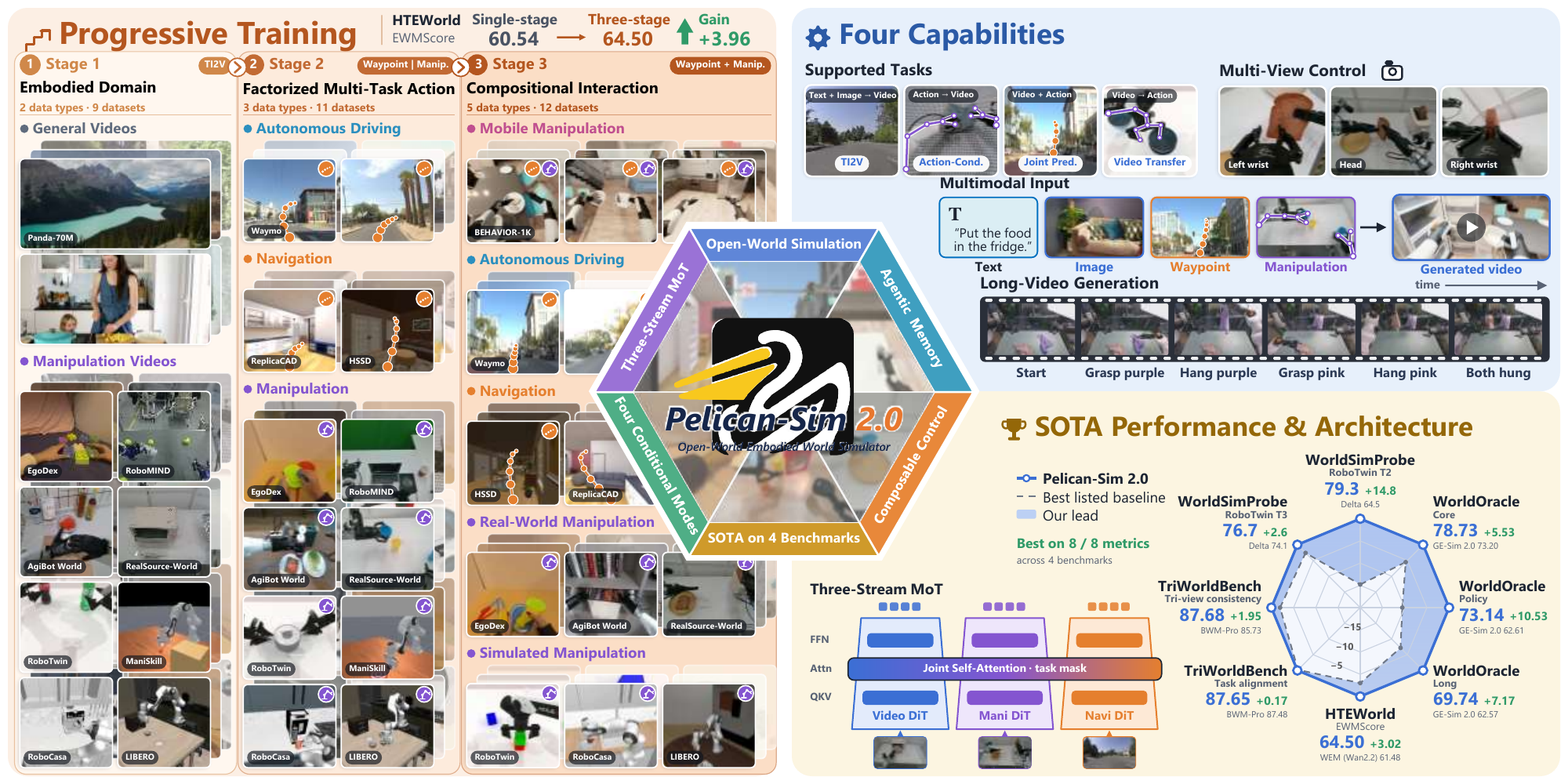}
    \caption[Overview of Pelican-Sim 2.0]{
        \textbf{Overview of Pelican-Sim 2.0.}
        The left panel traces training from visual dynamics to individual and joint control of movement and manipulation.
        The right panels show the simulator's capabilities and the Tri-stream DiT.
        Across WorldOracle, HTEWorld, WorldSimProbe, and TriWorldBench, \xsimfull{} outperforms state-of-the-art baselines on all eight metrics in the radar chart.
    }
    \label{fig:teaser}
\end{figure}
\endgroup

\clearpage
\section{Introduction}
\label{sec:introduction}
Scaling embodied intelligence to open-world environments involves both broad scene diversity and scalable, reproducible experimentation.
Real-world interaction offers direct physical realism, yet collecting trajectories and testing policies on hardware is costly, risky, and hard to reproduce.
Physics-based simulators~\citep{szot2021habitat,li2023behavior} provide safe, controllable, and repeatable trials, but extending them to new environments often requires substantial manual scene construction, asset creation, and physics modeling.
Built upon video foundation models~\citep{nvidia2025cosmospredict,pan2025model}, action-conditioned world models offer a complementary, data-driven alternative~\citep{zhu2024irasim,guo2025ctrlworld,quevedo2025evaluating}.
By learning dynamics directly from visual data, they reduce manual engineering while predicting how a scene evolves under different action sequences from the same initial observation.
These predicted rollouts help support data generation, model-based planning, and policy evaluation without physical resets~\citep{shang2026worldarena}.

However, existing action-conditioned world models~\citep{qiu2026gesim,bar2025navigation} remain largely confined to isolated settings, such as localized manipulation or standalone navigation.
Open-world embodied interaction instead often involves navigating between workspaces, manipulating objects, and revisiting earlier scenes---processes tightly coupled across space and time, where a robot's position determines what it can reach and its manipulations alter what it later observes~\mbox{\citep{lin2026world}}.
Simulating such interactions poses three key challenges.
\textbf{(1)~Composable control.} The simulator needs to support independently specified base and arm trajectories while predicting their joint effects~\citep{liang2026mmabc}.
For a fixed arm trajectory in the base frame, whether the gripper reaches a cup depends on where the base stops.
\textbf{(2)~Learning from \mbox{heterogeneous} supervision.} Training data span unlabeled videos~\citep{gao2026dreamdojo}, path-only navigation or driving datasets, and arm-only manipulation demonstrations, whereas jointly annotated mobile-manipulation trajectories remain scarce~\mbox{\citep{xue2026uniwam}}.
The simulator needs to learn how base and arm motions interact across these partially annotated sources.
\textbf{(3)~Long-horizon state consistency.} When a robot returns after many steps, an earlier view of the same table may be outdated if the cup was moved afterward, making it important for the simulator to identify which past observations reflect the scene's latest state~\mbox{\citep{xiao2025worldmem}}.

Our key insight is that a shared video space can support both control and memory for open-world simulation.
Representing controls as visual signals aligned with RGB frames~\citep{zou2026pelican,zhen2026action} allows global movement and local manipulation to be composed independently, while predicting a shared RGB target enables learning from abundant unlabeled and single-domain data~\citep{zhu2025unified} even when jointly annotated trajectories are scarce.
At the same time, past video frames preserve a temporal record of how the scene changes, providing the visual evidence needed to track updated object states over long horizons.

Building on this insight, we introduce \textbf{\xsimfull{}}, a unified world model simulator for open-world embodied interaction across navigation, autonomous driving, robotic manipulation, and mobile manipulation.
Given initial visual observations along with actions or task instructions, \xsimfull{} predicts future visual rollouts; under additional conditioning modes, the same model can also generate visual action sequences.
Figure~\ref{fig:teaser} illustrates our three-stage progressive training strategy, the simulator's multi-domain capabilities, and representative results across four benchmarks.

\textbf{To address~(1)}, we encode global base movement as a \emph{waypoint action video} and local arm articulation as a \emph{manipulation action video}, both temporally aligned with RGB observations.
When both controls are present, this alignment jointly reflects the evolving base pose and local arm motion.
We model the RGB, waypoint, and manipulation streams using a Mixture-of-Transformers~\citep{liang2024mixture} three-stream diffusion transformer (\textbf{Tri-stream DiT}) with specialized experts.
Task-masked joint self-attention combines whichever controls are available while preserving their distinct semantics, allowing base movement and arm articulation to be specified independently or jointly within a single trajectory.

\textbf{To address~(2)}, we introduce a three-stage progressive training strategy for cross-domain, multi-task world modeling.
Starting from a pretrained video generator~\citep{nvidia2025cosmospredict}, we first adapt its visual dynamics on general and embodied videos, and then learn factorized action grounding via multi-task training on movement-only and manipulation-only datasets~\citep{xu2026wode2e,mu2025robotwin}.
Finally, jointly annotated mobile-manipulation trajectories~\citep{behavior2025challenge} bridge the two control domains, enabling the three experts to capture the coupled consequences of base movement and arm articulation despite scarce joint supervision.
Operating in a shared video latent space with availability-aware supervision and task-dependent attention, this unified backbone supports four conditional prediction modes: image-conditioned video prediction, action-conditioned simulation, joint observation--action prediction, and \mbox{video-to-action transfer}.

\textbf{To address~(3)}, we introduce an \emph{Agentic Keyframe Memory} (AKM) module for long-horizon simulation.
Rather than retrieving arbitrary past views, a vision--language agent maintains structured records of visited scenes and links each manipulated object's latest observed state to a supporting keyframe; when structured records are unavailable, the same adapters accept keyframes retrieved directly from earlier generated clips.
Given the current instruction and viewpoint, AKM retrieves up to four relevant historical keyframes per clip, prioritizing updated scene states over outdated observations.
Gated attention then integrates these keyframe features into the RGB expert alongside recent observations and the initial frame.
We train the memory adapters after the three stages of base training while keeping all three experts frozen.

{\widowpenalty=10000
We evaluate \xsimfull{} across four complementary benchmarks covering action-conditioned execution fidelity and long-horizon coherence on WorldOracle~\citep{duan2026worldoracle}, multi-turn instruction following and state continuity on HTEWorld~\citep{lin2026world}, control coverage and source-behavior preservation on WorldSimProbe~\citep{co2026worldsimprobe}, and head-and-wrist multi-view consistency on TriWorldBench~\citep{liu2026triworldbench}.
Across these evaluations, \xsimfull{} outperforms strong baselines on key metrics and ranks first on the official TriWorldBench leaderboards for both tri-view consistency and task alignment.
Together, these results suggest that \xsimfull{} provides a promising foundation for scalable virtual interaction, candidate action comparison, and future policy planning and evaluation.
\par}

Our contributions are:
\begin{enumerate}
    \item \textbf{We introduce \xsimfull{}, a unified world model simulator with composable visual controls.}
    By aligning waypoint and manipulation action videos with RGB observations, our Tri-stream DiT unifies navigation, autonomous driving, robotic manipulation, and mobile manipulation in a single backbone.
    It accepts base and arm trajectories specified independently or jointly and supports four conditional prediction modes within one model.

    \item \textbf{We show that three-stage progressive training improves cross-domain, multi-task world modeling under scarce joint supervision.}
    Progressing from unlabeled visual dynamics adaptation to factorized single-domain grounding and jointly annotated mobile manipulation outperforms direct single-stage training, raising the SV Score to 78.29~(+3.66) on the WorldOracle-Core validation set and the EWMScore to 64.50~(+3.96) on HTEWorld.

    \item \textbf{We show that Agentic Keyframe Memory (AKM) improves long-horizon state consistency under a fixed keyframe budget.}
    Integrating instruction- and viewpoint-retrieved historical keyframes through lightweight adapters with the base experts frozen raises the SV Score to 63.28~(+1.81 over the same simulator without AKM) on the WorldOracle-Long validation set.

    \item \textbf{\xsimfull{} achieves leading performance on key metrics across four benchmarks and will be open-source.}
    Across all five WorldOracle settings, \xsimfull{} exceeds the strongest listed baselines by 5.53--10.53 SV Score points.
    On HTEWorld, it reaches an EWMScore of 64.50 and leads on 15 of 16 component metrics.
    On WorldSimProbe, it averages 62.38 across RoboTwin \mbox{T1--T4} (+5.38 over LingBot-VA~\citep{li2026lingbotva}), with RMFA scores of 79.30 on T2 and 76.67 on T3.
    On TriWorldBench, it ranks first among 79 entries in both tri-view consistency (87.68) and task alignment (87.65).
    We will release our code, model weights, and evaluation scripts to support future research.
\end{enumerate}

\section{Related Work}
\label{sec:related-work}

\paragraph{Embodied World Models and Visual Action Interfaces.}
Video foundation models such as Cosmos-Predict2.5~\citep{nvidia2025cosmospredict} and PAN~\citep{pan2025model} provide a basis for predictive world simulation across diverse environments. Embodied simulation further requires control interfaces that specify the intended interactions. Action-conditioned world models predict the visual consequences of robot commands~\citep{huang2025adapower}, providing learned environments for policy evaluation and virtual interaction~\citep{quevedo2025evaluating,guo2025ctrlworld}. IRASim~\citep{zhu2024irasim} emphasizes frame-level action alignment, whereas PrimeSim~\citep{davies2026primesim} combines a unified cross-embodiment action interface with frame-aligned conditioning, multi-view prediction, and long-horizon modeling. DreamDojo~\citep{gao2026dreamdojo} leverages human videos through continuous latent proxy actions, and Qwen-RobotWorld~\citep{zhang2026qwen} uses language to condition prediction across manipulation, navigation, and driving. Genie Envisioner~\citep{liao2026genie} integrates instruction-conditioned video generation, action decoding, and action-conditioned simulation in a common platform. These approaches expose different trade-offs between low-level precision, geometric interpretability, and annotation requirements.

Waypoint and trajectory representations capture the geometry of movement in robotic navigation and autonomous driving. ViNT~\citep{shah2023vint} represents navigation actions as relative waypoints. The Navigation World Model~\citep{bar2025navigation} predicts future observations from past views and navigation actions, while Vista~\citep{gao2024vista} conditions driving video generation on planned trajectories. \xsimfull{} renders movement trajectories as waypoint action videos and combines them with manipulation action videos to predict how base and arm motion jointly affect the scene.

Visual action interfaces also capture the geometry of articulated motion. Pelican-Sim 1.0~\citep{zou2026pelican} combines a unified numerical action space with camera-aligned action videos. Action Images~\citep{zhen2026action} renders robot actions as multi-view videos for policy learning, joint generation, and action labeling. Masked Visual Actions~\citep{alzayer2026mva} uses partially revealed robot or object trajectories for forward and inverse modeling. Dream4ACT~\citep{zhu2026dream4act} renders articulated configurations from prescribed virtual cameras and unifies forward, inverse, and joint prediction through masked flow matching.

\paragraph{Cross-domain Learning and Unified World--Action Modeling.}
Cross-embodiment data aggregation~\citep{openx2024embodiment} motivates learning reusable representations across robot platforms. For mobile manipulation, UniWAM~\citep{xue2026uniwam} combines separate navigation and manipulation encoders and heads with image-plane supervision; MM-ABC~\citep{liang2026mmabc} coordinates mobility and manipulation streams using masked joint attention and a training-only future branch; ABot-M0.5~\citep{chen2026abotm05} uses intermediate latent actions and a dual-level Mixture-of-Transformers architecture. These works motivate specialization for movement and articulation.

Complementary approaches unify observation and action prediction~\citep{zhang2026pelicanunify,ding2026pelicanvla}: UVA~\citep{li2025uva} uses separate diffusion decoders and masked-input training; UWM~\citep{zhu2025unified} varies modality-specific diffusion timesteps to support policy learning, forward and inverse dynamics, and video generation, including learning from action-free videos; Motus~\citep{bi2026motus} integrates understanding, video, and action experts; Flex-$\pi$~\citep{yan2026flex} uses multiple streams and stream dropout for flexible inference. LingBot-VA~\citep{li2026lingbotva} integrates visual and action tokens in a Mixture-of-Transformers architecture for autoregressive prediction and closed-loop robot control. Building on modality-specialized computation in MoT~\citep{liang2024mixture} and unified video--action modeling, our Tri-stream DiT specializes its streams for RGB and two complementary visual controls (see also~\citep[Sec.~IV-E]{wen2026dependency}). Availability-aware supervision and task-dependent attention jointly accommodate movement-only, manipulation-only, hybrid, and action-free samples. Our focus is the integration of established conditional modeling principles with factorized geometric controls and heterogeneous cross-domain supervision for environment simulation.

Progressive training transfers pretrained visual priors to embodied prediction and control. Motus~\citep{bi2026motus} adapts a video generator to embodied data before unified latent-action training and target-robot fine-tuning. DreamDojo~\citep{gao2026dreamdojo} transfers interaction knowledge from human videos to robot-conditioned prediction. PrimeSim~\citep{davies2026primesim} combines cross-embodiment mid-training with autoregressive post-training for long-horizon simulation. In \xsimfull{}, we extend progressive training beyond adaptation to a specific robot to model the joint effects of movement and manipulation on the environment. We start with RGB observations, introduce trajectories annotated with either movement or manipulation, and finally train on trajectories annotated with both.

\paragraph{Long-horizon Simulation and Visual Memory.}
Persistent scene context is especially important when agents revisit previously observed regions~\citep{lu2026persistent} or interact with the same object across instructions. WEM~\citep{lin2026world} uses world--ego decomposition and vision--language state prediction to balance scene stability with instruction following. PrimeSim~\citep{davies2026primesim} combines hierarchical temporal memory with autoregressive posttraining, and Ctrl-World~\citep{guo2025ctrlworld} retrieves pose-conditioned historical observations for manipulation. In interactive scene generation, WorldMem~\citep{xiao2025worldmem} associates historical frames with state information such as poses and timestamps, Context as Memory~\citep{yu2025context} retrieves views according to camera field-of-view overlap, and VMem~\citep{li2025vmem} indexes historical views using 3D surfels. DecMem~\citep{yang2026decmem} separates sparse access to global history from anchored local context to support consistent long-horizon extrapolation. These approaches highlight the complementary roles of historical evidence and local temporal continuity.

Our Agentic Keyframe Memory (AKM) module complements temporal and geometry-based retrieval by organizing past observations around task-relevant scenes and object states. During training, an external vision--language agent maintains a structured record of visited scenes and links each object's latest observed state to a supporting keyframe. The current instruction and viewpoint guide the selection of up to four references per clip. AKM encodes each reference independently and integrates its features into the RGB expert through gated attention. This design separates memory maintenance from video generation without appending the full history to the input sequence. When structured records are unavailable, the same adapters accept keyframes retrieved directly from previously generated clips (Section~\ref{sec:agentic-memory}).

\section{Method}
\label{sec:method}
\begin{figure}[!ht]
    \centering
    \includegraphics[width=\linewidth]{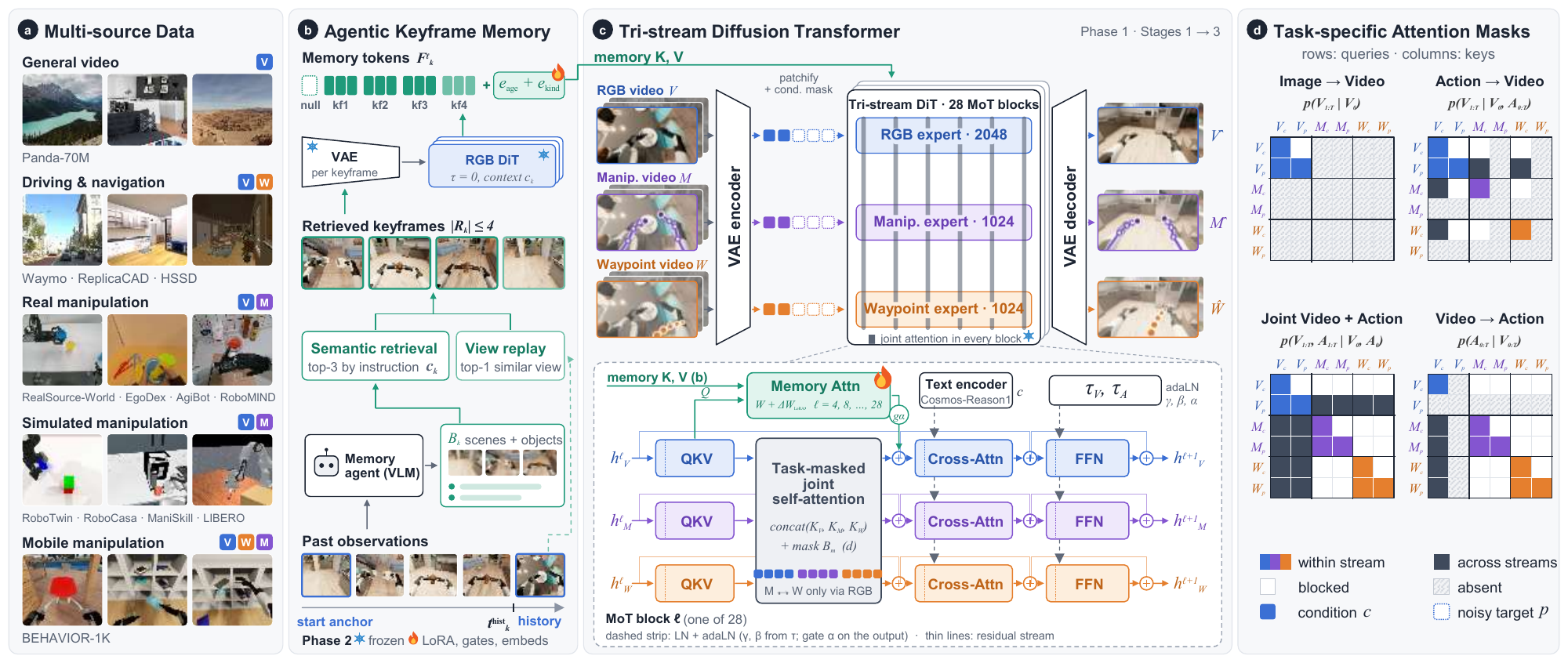}
    \caption[Pelican-Sim 2.0 framework]{
        \textbf{Pelican-Sim 2.0 framework.}
        \textbf{(a)} Training sources provide RGB video ($V$)
        alone or paired with waypoint video ($W$),
        manipulation video ($M$), or both.
        \textbf{(b)} Agentic keyframe memory retrieves up to
        four past keyframes per clip and supplies their features
        to the RGB expert through gated attention.
        \textbf{(c)} The Tri-stream DiT couples three specialized
        experts through task-masked joint self-attention.
        The two action experts exchange information through
        the RGB stream.
        \textbf{(d)} Task-specific masks govern token visibility
        for image-conditioned video prediction,
        action-conditioned simulation, joint observation--action
        prediction, and video-to-action transfer.
    }
    \label{fig:framework}
\end{figure}

Figure~\ref{fig:framework} provides an overview of \xsimfull{}.
We factorize visual actions into waypoint and manipulation videos and use the Tri-stream DiT to model their coupled effects on the scene \mbox{(Sections~\ref{sec:visual-action-representation}--\ref{sec:three-stream-dit})}.
A unified conditional objective supports progressive training across datasets with different action annotations \mbox{(Sections~\ref{sec:multi-task-world-modeling}--\ref{sec:progressive-training})}.
Agentic Keyframe Memory (AKM) extends the simulator's temporal context by retrieving relevant observations from earlier clips (Section~\ref{sec:agentic-memory}).

\subsection{Unified and Composable Visual Action Representation}
\label{sec:problem-formulation}
\label{sec:visual-action-representation}
In mobile manipulation, the base path determines which objects the robot can reach, and the arm motion determines how it interacts with them. To specify these motions independently, we represent each as a video synchronized with the RGB observations. For a clip of $T+1$ frames, we define the paired controls $\mathcal A$ and the full trajectory $X$ as
\begin{equation}
\mathcal A=(W,M),\qquad X=(V,W,M).
\label{eq:visual-action-components}
\end{equation}
Here $V=V_{0:T}$ contains the RGB observations, $W=W_{0:T}$ depicts the path ahead of the agent, and $M=M_{0:T}$ depicts joint and gripper motion. Given the initial observation $V_0$, both controls, and an optional instruction $c$, the simulator with parameters $\theta$ samples future observations as
\[
\widehat V_{1:T}\sim p_\theta(V_{1:T}\mid V_0,W_{0:T},M_{0:T},c).
\]
The action inputs depend on the task. We use $W$ for navigation and driving, $M$ for fixed-base manipulation, and both for mobile manipulation.

\paragraph{Waypoint action video.}
We render each frame $W_t$ from the agent's position and heading at time $t$. For driving, we project future 3D waypoints onto the current image plane using the camera intrinsics and extrinsics. For indoor navigation, we draw the path on the ground plane in an egocentric view. In both cases, the rendering changes as the agent advances or turns along the route.

\paragraph{Manipulation action video.}
We use the camera-aligned skeleton representation of Pelican-Sim 1.0~\citep{zou2026pelican} to construct $M_t$. We apply forward kinematics to the recorded joint configuration, project the 3D joints and gripper links into the observation camera, and render the skeleton on a white canvas. We encode gripper aperture by color to distinguish different openings at a fixed wrist pose. We apply the same crop and resize operations to the skeleton and RGB frames.

\paragraph{Geometric composition.}
When the base path changes, the camera geometry determines whether the arm video must change with it. Let $\mathbf T^a_b(t)$ map coordinates from frame $b$ to frame $a$, and let $\overline{\mathbf p}^{\mathrm{base}}_j(\mathbf q_t)$ denote the homogeneous coordinates of robot point $j$ in the base frame at joint configuration $\mathbf q_t$. Its world position and image projection are
\begin{align}
\overline{\mathbf p}^{\mathrm{world}}_j(t)
 &=\mathbf T^{\mathrm{world}}_{\mathrm{base}}(t)\,
   \overline{\mathbf p}^{\mathrm{base}}_j(\mathbf q_t),
\label{eq:global-local-motion}\\
\mathbf u_j(t)
 &=\pi\!\left(\mathbf K_t[\mathbf I_3\;\mathbf 0]\,
   \mathbf T^{\mathrm{cam}}_{\mathrm{world}}(t)\,
   \overline{\mathbf p}^{\mathrm{world}}_j(t)\right),
\label{eq:visual-projection}
\end{align}
where $\mathbf K_t$ is the camera intrinsic matrix and $\pi([x,y,z]^\top)=[x/z,y/z]^\top$ for $z>0$. For a camera rigidly attached to the base, the product $\mathbf T^{\mathrm{cam}}_{\mathrm{world}}(t)\mathbf T^{\mathrm{world}}_{\mathrm{base}}(t)$ is constant. At a given joint configuration, changing the base path therefore changes the view of the scene while leaving the projected arm pose unchanged. With a fixed external camera, the same edit generally requires reprojecting the arm. In either case, the chosen path must bring the target within reach for a grasp to be feasible.

\subsection{Tri-stream Diffusion Transformer}
\label{sec:three-stream-dit}
Although movement and manipulation can be specified independently, the simulator must predict their combined effect on the scene. As illustrated in Figure~\ref{fig:framework}(c), our Tri-stream DiT uses a Mixture-of-Transformers architecture~\citep{liang2024mixture} in which task-masked attention connects specialized RGB, waypoint, and manipulation experts.

\paragraph{Stream-specific experts.}
The RGB DiT uses the Cosmos-Predict2.5 architecture~\citep{nvidia2025cosmospredict}. We initialize the waypoint and manipulation DiTs from the adapted RGB checkpoint of Stage~1 (Section~\ref{sec:progressive-training}), linearly interpolating the weights to match parameter shapes and rescaling them when the input dimension changes.

An action stream contributes tokens only when it serves as a conditioning input or a prediction target. For each active stream $s\in\{V,W,M\}$, a shared video encoder maps $X^s$ to a latent grid $Z^s=E(X^s)$. We concatenate a binary mask along the channel dimension to distinguish conditioning frames ($1$) from prediction targets ($0$). Each expert embeds patches of the resulting grid into tokens $H^s$.

\paragraph{Task-masked joint self-attention.}
The input mask identifies each token's role. A separate attention mask determines which tokens it can read. At each layer, expert $s$ computes its own queries $Q^s$, keys $K^s$, and values $U^s$. We concatenate the keys and values of all active streams along the token dimension to obtain $K$ and $U$. For a head of dimension $d$ and task $m$, the attention output is
\begin{equation}
Y^s=\operatorname{softmax}\!\left(\frac{Q^s K^\top}{\sqrt d}+B_m^s\right)U,
\qquad
B^s_{m,ij}=\begin{cases}
0 & \text{if query }i\text{ may read key }j,\\
-\infty & \text{otherwise}.
\end{cases}
\label{eq:three-stream-attention}
\end{equation}
Within each stream, conditioning tokens attend only to the conditioning prefix, whereas target tokens attend to the entire stream. Across streams, each action expert communicates only with the RGB expert. Table~\ref{tab:three-stream-attention} specifies the permitted connections for each task.

\begin{table}[H]
\centering
\caption{\textbf{Cross-stream visibility in Tri-stream DiT.} The columns group queries by token role (conditioning input or prediction target). Each entry specifies which keys they can attend to in the other stream. \emph{All} includes current noisy estimates, \emph{None} blocks cross-stream access, and a dash denotes absent queries or an inactive stream. The same rules apply to each active action expert.}
\label{tab:three-stream-attention}
\tablebodyfont
\begin{tabular*}{\linewidth}{@{\extracolsep{\fill}}lcccc@{}}
\toprule
& \multicolumn{2}{c}{RGB queries read actions} & \multicolumn{2}{c}{Action queries read RGB} \\
\cmidrule(lr){2-3}\cmidrule(lr){4-5}
Task & Conditioning & Target & Conditioning & Target \\
\midrule
Image-conditioned video prediction & -- & -- & -- & -- \\
Action-conditioned video prediction & None & All & Prefix & -- \\
Joint observation--action prediction & Noisy only & All & All & All \\
Video-to-action transfer & None & -- & -- & All \\
\bottomrule
\end{tabular*}
\end{table}

\paragraph{Information flow across streams.}
In action-conditioned video prediction, only RGB targets read the controls, which in turn can read only the RGB prefix. In joint prediction, action tokens read all RGB tokens. RGB targets read all action tokens, whereas the RGB prefix reads only noisy action targets. RGB tokens can thus relay information between action experts across layers. In video-to-action transfer, action targets read the full RGB clip.

\subsection{Multi-task Conditional World Modeling}
\label{sec:multi-task-world-modeling}
\label{sec:task-masked-training}
\label{sec:heterogeneous-data}
A clip may provide one control, both controls, or RGB alone. Let $A$ denote the available controls in $\mathcal A$. The same arm motion can guide video prediction or serve as a target for video-to-action transfer. To support both roles, we partition the active stream--time indices into conditioning regions $\mathcal K_m$ and targets $\mathcal U_m$ for each task $m$. Using the task-specific attention masks illustrated in Figure~\ref{fig:framework}(d) and specified in Table~\ref{tab:three-stream-attention}, we train a single model to estimate the conditional distribution
\begin{equation}
p_\theta(X_{\mathcal U_m}\mid X_{\mathcal K_m},c;m).
\label{eq:conditional-task}
\end{equation}

\paragraph{Conditional prediction tasks.}
Image-conditioned video prediction generates future RGB frames from an initial observation. Action-conditioned video prediction also takes the full control sequence $A_{0:T}$ as input. Joint observation--action prediction extends both the RGB and action prefixes. When available, the initial waypoint frame already shows the path ahead. Video-to-action transfer recovers the control videos from the observed RGB sequence.

\paragraph{Task-masked rectified flow.}
The same partition determines where we add noise and evaluate the prediction loss. For each active stream $s$, the target mask $P_m^s$ equals one on $\mathcal U_m$ and zero on $\mathcal K_m$. Given independent Gaussian noise $\epsilon^s\sim\mathcal N(0,I)$ and noise level $\sigma_s$, we interpolate between the clean latent $Z^s$ and noise on the target regions~\citep{liu2023rectifiedflow},
\begin{equation}
\widetilde Z^s=Z^s+P_m^s\odot\sigma_s(\epsilon^s-Z^s),
\qquad v^s=\epsilon^s-Z^s.
\label{eq:rectified-flow-target}
\end{equation}
We supervise the predicted velocity $\widehat v_\theta^s$ only at target positions. We sample separate noise levels for RGB and actions, with both action streams sharing the same level. During base training the conditioning latents remain clean. We perturb the recent history only during memory adaptation and rollout (Section~\ref{sec:agentic-memory}).

\paragraph{Geometry-aware loss weighting.}
For action targets, we concentrate the loss on regions that encode motion. We extract a foreground mask for the arms and grippers in $M$ and separate masks for frame-to-frame changes and turn markers in $W$. We dilate each mask, map it to the latent grid by spatiotemporal max pooling, and upweight the marked positions. Multiplying the two waypoint weight maps gives the highest weight to their overlap.

Let $\omega_i^s$ denote the resulting weight at spatiotemporal position $i$ in action stream $s$, with zero weight for invalid annotations. For latents with $C$ channels, the normalized velocity loss is
\begin{equation}
\ell_s =
\frac{\sum_i P_{m,i}^s\,\omega_i^s
\left\|\widehat v_{\theta,i}^s-v_i^s\right\|_2^2}
{C\sum_i P_{m,i}^s\,\omega_i^s},
\qquad s\in\{W,M\}.
\label{eq:geometry-weighted-loss}
\end{equation}
We set $\ell_s=0$ if no target has positive weight. Let $\ell_V$ denote the mean squared velocity error on RGB targets and $\mathcal S_m$ the action streams predicted in task $m$. We combine the RGB and action losses as
\begin{equation}
\mathcal L_m =
b_V\overline w_V\ell_V+
\frac{\overline w_A}{\max(1,|\mathcal S_m|)}
\sum_{s\in\mathcal S_m}\lambda_s\ell_s,
\qquad \lambda_W=1,\quad\lambda_M=5,
\label{eq:task-masked-loss}
\end{equation}
where $b_V$ indicates whether the task predicts RGB, $\lambda_s$ weights each action stream, and $\overline w_V$ and $\overline w_A$ are the batch-averaged flow schedule weights. Averaging over the predicted action streams keeps the scale of the action loss comparable across clips with one or both controls.

\paragraph{Conditional generation.}
At inference, we use the same task partition to initialize targets with Gaussian noise and restore conditioning latents at each denoising step. In joint prediction, we update RGB and the active controls together. In video-to-action transfer, we hold RGB fixed and decode the predicted controls as waypoint or skeleton videos. Executing these trajectories on a robot requires a separate mapping to feasible robot commands.

\subsection{Progressive Cross-domain Training}
\label{sec:progressive-training}
The four tasks specify what the simulator predicts from each clip, while the data source determines which controls are available (Figure~\ref{fig:framework}(a)). To learn from navigation and manipulation data collected separately, we introduce supervision in three stages (Table~\ref{tab:progressive-training-overview}). We first learn visual dynamics from RGB alone, then learn the effects of each control, and finally model their interaction on jointly annotated trajectories. The objective in Equation~(\ref{eq:task-masked-loss}) accommodates the streams available at each stage.

\begin{table}[H]
\centering
\caption{\textbf{Progressive supervision for the base simulator.} $V$, $W$, and $M$ denote RGB, waypoint, and manipulation videos. The last column shows the largest set of streams active on a single sample. RGB-only samples use image-conditioned video prediction throughout.}
\label{tab:progressive-training-overview}
\tablebodyfont
\begin{tabular*}{\linewidth}{@{\extracolsep{\fill}}lccc@{}}
\toprule
Stage & New supervision & Prediction tasks & Active streams \\
\midrule
1. Visual dynamics & RGB sequences & Image-conditioned & $V$ \\
2. Action grounding & Individual controls & All four & $(V,W)$ or $(V,M)$ \\
3. Compositional interaction & Paired controls & All four & $(V,W,M)$ \\
\bottomrule
\end{tabular*}
\end{table}

\paragraph{Stage 1. Cross-domain visual dynamics adaptation.}
We initialize the RGB DiT from Cosmos-Predict2.5~\citep{nvidia2025cosmospredict} and train it on general and embodied videos. Image-conditioned video prediction teaches the RGB expert to model changes in viewpoint, robot motion, and object interactions without requiring action annotations.

\paragraph{Stage 2. Factorized action grounding.}
We initialize the two action experts from the Stage~1 checkpoint as described in Section~\ref{sec:three-stream-dit} and train all three experts. Navigation and driving clips pair RGB with waypoints, while manipulation clips pair RGB with arm and gripper motion. Both types of clips update the same RGB expert. Applying all four tasks to these clips teaches the model to predict the effects of each control and to infer the control from its effects.

\paragraph{Stage 3. Compositional interaction learning.}
To learn how the two controls interact, we add mobile-manipulation clips from BEHAVIOR-1K~\citep{li2023behavior} to the single-control mixture. Each clip contains synchronized RGB, waypoint, and manipulation videos. For example, as the robot approaches an object and reaches for it, both controls condition the same RGB prediction. Joint prediction also supervises the future base and arm motions alongside the RGB frames.

\paragraph{Training data.}
For manipulation, we combine real-world demonstrations from RealSource World~\citep{realsource2025world}, RoboMIND~\citep{wu2025robomind}, and AgiBot World~\citep{bu2025agibot} with simulated trajectories from RoboTwin~\citep{mu2025robotwin}, LIBERO~\citep{liu2023libero}, ManiSkill~\citep{tao2025maniskill}, and RoboCasa~\citep{nasiriany2024robocasa}.
We sample the AgiBot DexHand subset separately.
For navigation, we render trajectories in ReplicaCAD~\citep{szot2021habitat} and HSSD~\citep{khanna2024hssd} scenes. Driving trajectories come from the Waymo Open Dataset for End-to-End Driving~\citep{xu2026wode2e}.

\FloatBarrier

\subsection{Agentic Keyframe Memory (AKM)}
\label{sec:long-horizon-extensions}
\label{sec:agentic-memory}
The base simulator predicts one clip at a time. When a robot returns to a workspace after moving an object, the initial frame may show its old location and the recent frames may omit it entirely. AKM retrieves earlier views that can reveal where the robot left the object.

For clip $k$, let $\mathcal H_k$ contain the episode's initial frame and the recent observations. As shown in Figure~\ref{fig:framework}(b), AKM uses the current instruction $c_k$ and viewpoint to select up to four reference images $\mathcal R_k$ from the episode history. These images supplement $\mathcal H_k$ and any available controls $A_k$ in the prediction of the next clip,
\begin{equation}
\widehat V^{(k)}\sim p_\theta\!\left(V^{(k)}\mid\mathcal H_k,A_k,c_k,\mathcal R_k\right).
\label{eq:akm-rollout}
\end{equation}
During training, a vision--language agent builds a record of scenes and objects for retrieval. During HTEWorld evaluation, we retrieve frames directly from the generated history. Both modes use the same gated attention mechanism to incorporate the selected images into the RGB expert.

\paragraph{Building the training memory.}
The agent processes successive segments of the head-camera video, updating its previous record with newly observed frames. It retains scene keyframes and records a persistent identifier, identity description, latest observed state, and supporting image for each tracked object. We reject duplicate or retired identifiers and references to images outside the supplied set. At the start of a clip, we use the latest record from a completed segment. The descriptions guide retrieval. The selected images provide the visual evidence for generation.

\paragraph{Instruction-guided retrieval.}
We select up to three frames relevant to the instruction. Let $d_i$ be the clip caption for keyframe $I_i$ and $\mathcal D_i$ the associated object descriptions. Using unit-normalized term frequency--inverse document frequency (TF--IDF) vectors $v(\cdot)$, we compute object and scene relevance as
\begin{equation}
s_i^{\mathrm{obj}}=\max_{d\in\mathcal D_i}\langle v(c_k),v(d)\rangle,
\qquad
s_i^{\mathrm{scene}}=\langle v(c_k),v(d_i)\rangle .
\label{eq:akm-text}
\end{equation}
We compute inverse document frequencies offline over the episode's captions and distinct object descriptions. Only frames preceding the recent history window are eligible. We assign zero object relevance to frames without object entries. We select up to two frames with the highest positive object scores, then the remaining frame with the highest scene score. We fill unused instruction slots in descending order of $\max(s_i^{\mathrm{obj}},s_i^{\mathrm{scene}})$, favoring more recent frames in a tie.

\paragraph{View-guided retrieval.}
A robot may revisit the same location under a different instruction. We therefore reserve the fourth slot for a visual match. We find the earlier view most similar to the current view and retrieve the frame one clip after that match. For a clip starting at $t_k$ with duration $\Delta_k$, let $x_t$ denote a flattened $40\times30$ RGB thumbnail with mean pixel value $\bar x_t$. We match views by normalized cross-correlation,
\begin{equation}
u_t=\frac{x_t-\bar{x}_t\mathbf{1}}{\max(\|x_t-\bar{x}_t\mathbf{1}\|_2,10^{-6})},
\qquad
t^\star=\underset{t\,\leq\,t_k-\Delta_k-10\,\mathrm{s}}{\arg\max}\,
\langle u_{t_k},u_t\rangle .
\label{eq:akm-view}
\end{equation}
We select the frame nearest to $t^\star+\Delta_k$ among those at least ten seconds before $t_k$. We discard this reference if it lies within one second of the history window. Otherwise, we remove instruction matches within one second of it. We fill any remaining slots with the initial frame if available, followed by the most recent eligible frames. The RGB stream also receives the initial frame separately as an anchor.

\paragraph{Independent keyframe encoding.}
Retrieved images can be far apart in time. To avoid treating them as consecutive frames, we encode each image independently into a clean VAE latent. The frozen RGB DiT processes each latent at timestep zero with instruction $c_k$. At RGB blocks $4,8,12,16,20,24,$ and $28$, we cache the normalized inputs to self-attention and reuse them across denoising steps for the current clip. We augment these features with the age and type of each reference $i$ at block $\ell$,
\begin{equation}
F_{k,i}^{\ell}=\operatorname{sg}\!\left(E_V^{\ell}(I_i,c_k)\right)
    +e_{\mathrm{age}}(\widetilde a_{k,i})+e_{\mathrm{kind}}(r_i),
\label{eq:keyframe-features}
\end{equation}
where $E_V^\ell$ denotes the cached features and $\operatorname{sg}$ stops gradients through the encoder. Each spatial token receives a learned embedding of the reference type $r_i$ (initial, scene, or object) and a projection of 128 sinusoidal features of $\log(1+\widetilde a_{k,i})$. For supplementary frames, $\widetilde a_{k,i}$ is the elapsed time in seconds. We set it to zero for instruction and view matches. Retrieval always uses the original timestamps.

\paragraph{Gated memory attention.}
At each of these seven blocks, RGB tokens query the cached reference features through a parallel attention branch. We concatenate the reference tokens and prepend a learned null token to form $F_k^\ell$. The memory branch uses the same normalized RGB input $H_k^\ell$ as self-attention and contributes the residual
\begin{equation}
\Delta H_k^{\ell}=\alpha_{\ell}\,g_{\ell}\odot
\widetilde W_O^{\ell}\operatorname{Attn}\!\left(
\widetilde W_Q^{\ell}H_k^{\ell},
\widetilde W_K^{\ell}F_k^{\ell},
\widetilde W_V^{\ell}F_k^{\ell}\right),
\label{eq:keyframe-attention}
\end{equation}
where each projection $\widetilde W=W+BA$ combines a frozen RGB projection with a trainable rank-128 update. Memory keys use their spatial rotary positions and the temporal position of the first latent frame. We add $\Delta H_k^\ell$ to the RGB residual stream immediately before adding the self-attention output. In subsequent blocks, action tokens can read the updated RGB features wherever the task mask permits. We initialize the channel gate $g_\ell$ to one and the scalar $\alpha_\ell$ to zero so the branch initially preserves the base model's predictions. With no valid keyframes, it returns zero.

\paragraph{History perturbation.}
As a rollout progresses, the simulator conditions on its own predictions, which may contain errors. We mimic this uncertainty during post-training by varying the length and noise level of the recent history. For image-conditioned video prediction and joint prediction, we sample one or two history latents with equal probability, capped by the available history. These correspond to one or five observed frames, respectively. Action-conditioned video prediction uses one RGB history latent. Video-to-action transfer conditions on the full RGB clip.

For a history latent $Z_h$, we use the perturbed condition
\begin{equation}
\widetilde Z_h=(1-\sigma_h)Z_h+\sigma_h\epsilon_h,
\qquad \epsilon_h\sim\mathcal N(0,I),\qquad
\sigma_h\sim\tfrac12\delta_0+\tfrac12\mathcal U(0,0.25),
\label{eq:history-perturbation}
\end{equation}
where $\delta_0$ denotes a point mass at zero. We draw one noise level per sample and pass the corresponding timestep to the model. In joint prediction, the RGB and action prefixes share this noise level. The perturbed prefixes remain conditioning inputs and receive no prediction loss. The initial anchor and keyframe references remain clean.

\section{Experiments}
\label{sec:experiments}
\subsection{Evaluation Setup}
We fine-tune the base simulator on each benchmark's training data. WorldOracle and WorldSimProbe test how faithfully the simulator reproduces recorded actions under changes in task and control source. HTEWorld tests continuity across successive instructions. TriWorldBench tests whether three synchronized views depict the same interaction. We compare the methods listed in each table and report full leaderboard ranks for TriWorldBench.

\subsection{Execution fidelity and long-horizon coherence on WorldOracle}
WorldOracle pairs each prediction with a real execution from the same initial observation and action sequence~\citep{duan2026worldoracle}. Core covers the first 30 seconds of human-operated trajectories, Long covers full episodes, and Policy replays actions recorded from autonomous policies on AgiBot G2. Table~\ref{tab:worldoracle} reports physical state correctness (PSC), key interaction area fidelity (KIAF), interaction spatial alignment (ISA), and their single-view mean (SV Score).

\begin{table}[htbp]
    \centering
    \caption{\textbf{Action-conditioned simulation on WorldOracle.} Scores come from the \href{https://worldoracle-benchmark.github.io/leaderboard.html\#leaderboard}{official leaderboard}. SV Score averages physical state correctness (PSC), key interaction area fidelity (KIAF), and interaction spatial alignment (ISA). Bold and underline mark the best and second-best scores shown. Parentheses give gains over the best listed baseline, computed from displayed scores. Dashes denote unreported results.}
    \label{tab:worldoracle}
\densetablebodyfont
\setlength{\tabcolsep}{1.6pt}
    \newcommand{\svgain}[1]{\kern0.12em{\fontsize{7.5}{9}\selectfont (+#1)}}

    \begin{tabular*}{\linewidth}{@{\extracolsep{\fill}}lcccccccccccc@{}}
        \toprule
        \textbf{AgiBot G2} & \multicolumn{4}{c}{\textbf{Core}} & \multicolumn{4}{c}{\textbf{Policy}} & \multicolumn{4}{c}{\textbf{Long}} \\
        \cmidrule(lr){2-5}\cmidrule(lr){6-9}\cmidrule(lr){10-13}
        Method & PSC & KIAF & ISA & SV Score & PSC & KIAF & ISA & SV Score & PSC & KIAF & ISA & SV Score \\
        \midrule
        Vid2World~\citep{huang2025vid2world} & 59.80 & 25.00 & 26.03 & 36.94 & 37.27 & 25.51 & 35.80 & 32.86 & 40.61 & 8.74 & 6.68 & 18.68 \\
        ABot-PhysWorld~\citep{chen2026abotphysworld} & 64.39 & 29.02 & 52.04 & 48.48 & 24.70 & 26.79 & 40.71 & 30.74 & 35.15 & 7.93 & 13.51 & 18.87 \\
        IRASim~\citep{zhu2024irasim} & 60.45 & 38.49 & 53.88 & 50.94 & 50.72 & 32.75 & 51.14 & 44.87 & 47.25 & 26.21 & 38.14 & 37.20 \\
        Ctrl-World~\citep{guo2025ctrlworld} & 55.44 & 41.10 & 58.00 & 51.51 & 25.01 & 33.36 & 43.35 & 33.91 & 44.54 & 23.87 & 30.13 & 32.85 \\
        DreamDojo~\citep{gao2026dreamdojo} & 57.51 & 44.77 & 54.36 & 52.22 & 37.25 & 36.99 & 52.83 & 42.36 & 43.94 & 25.48 & 18.01 & 29.15 \\
        Cosmos 3~\citep{nvidia2026cosmos3} & 56.31 & 41.66 & 67.14 & 55.03 & 31.52 & 34.25 & 59.75 & 41.84 & 38.36 & 21.28 & 25.27 & 28.30 \\
        GigaWorld-1~\citep{giga2026gigaworld} & 59.30 & 40.12 & 70.65 & 56.69 & 33.34 & 33.41 & 50.11 & 38.96 & 54.31 & 24.67 & 57.38 & 45.45 \\
        PrimeSim~\citep{davies2026primesim} & 72.31 & 42.84 & 64.05 & 59.73 & - & - & - & - & \underline{59.94} & 26.24 & 39.71 & 41.96 \\
        BWM~\citep{bwm2026model} & 66.07 & 52.87 & 79.30 & 66.08 & 51.92 & 44.63 & 75.23 & 57.26 & 52.50 & 37.43 & 73.67 & 54.53 \\
        HWM-AC~\citep{wang2026dianjing} & \underline{74.96} & 51.82 & 76.66 & 67.81 & \underline{57.39} & 42.51 & 71.06 & 56.99 & 57.13 & 37.80 & 61.83 & 52.25 \\
        GE-Sim 2.0~\citep{qiu2026gesim} & 70.11 & \underline{67.79} & \underline{81.69} & \underline{73.20} & 50.21 & \underline{58.61} & \underline{78.99} & \underline{62.61} & 57.29 & \underline{56.67} & \underline{73.73} & \underline{62.57} \\
        \midrule
        \oursresultrow & \textbf{83.76} & \textbf{68.26} & \textbf{84.18} & \textbf{78.73}\svgain{5.53} & \textbf{77.94} & \textbf{62.22} & \textbf{79.28} & \textbf{73.14}\svgain{10.53} & \textbf{68.91} & \textbf{60.12} & \textbf{80.20} & \textbf{69.74}\svgain{7.17} \\
        \bottomrule
    \end{tabular*}
    \par\medskip
    \begin{tabular*}{\linewidth}{@{\extracolsep{\fill}}lcccccccc@{}}
        \toprule
        \textbf{YAM} & \multicolumn{4}{c}{\textbf{Core}} & \multicolumn{4}{c}{\textbf{Long}} \\
        \cmidrule(lr){2-5}\cmidrule(lr){6-9}
        Method & PSC & KIAF & ISA & SV Score & PSC & KIAF & ISA & SV Score \\
        \midrule
        Vid2World~\citep{huang2025vid2world} & 58.85 & 28.89 & 22.71 & 36.82 & 36.02 & 8.33 & 5.56 & 16.64 \\
        ABot-PhysWorld~\citep{chen2026abotphysworld} & 62.13 & 18.21 & 38.04 & 39.46 & 26.03 & 4.53 & 9.17 & 13.24 \\
        Ctrl-World~\citep{guo2025ctrlworld} & 47.78 & 35.53 & 53.49 & 45.60 & 28.42 & 19.33 & 21.32 & 23.02 \\
        IRASim~\citep{zhu2024irasim} & 52.12 & 39.83 & 51.31 & 47.75 & 41.40 & 30.60 & 38.39 & 36.80 \\
        DreamDojo~\citep{gao2026dreamdojo} & 51.62 & 45.76 & 55.85 & 51.08 & 37.31 & 28.28 & 19.98 & 28.52 \\
        Cosmos 3~\citep{nvidia2026cosmos3} & 58.70 & 39.89 & 68.85 & 55.81 & 47.02 & 15.83 & 35.28 & 32.71 \\
        GigaWorld-1~\citep{giga2026gigaworld} & 54.76 & 46.32 & 71.42 & 57.50 & 49.05 & 32.83 & 57.31 & 46.40 \\
        BWM~\citep{bwm2026model} & 60.95 & 49.44 & \underline{78.34} & 62.91 & 53.80 & 38.84 & \textbf{71.55} & \underline{54.73} \\
        GE-Sim 2.0~\citep{qiu2026gesim} & 58.50 & 54.93 & 75.48 & 62.97 & 43.47 & \underline{44.76} & 59.79 & 49.34 \\
        HWM-AC~\citep{wang2026dianjing} & \underline{74.66} & \underline{55.83} & 77.13 & \underline{69.21} & \underline{58.09} & 41.91 & 63.49 & 54.50 \\
        \midrule
        \oursresultrow & \textbf{82.49} & \textbf{71.43} & \textbf{81.44} & \textbf{78.45}\svgain{9.24} & \textbf{63.56} & \textbf{56.45} & \underline{71.19} & \textbf{63.74}\svgain{9.01} \\
        \bottomrule
    \end{tabular*}
\end{table}

\paragraph{Results.}
\xsimfull{} achieves the highest SV Score among the methods in Table~\ref{tab:worldoracle} across all five settings, outperforming the strongest listed baselines by 5.53--10.53 points. Notably, the largest gain occurs on the AgiBot G2 Policy track, where physical state correctness improves from 50.21 to 77.94 over GE-Sim 2.0, highlighting more faithful prediction of action-induced state changes. Our camera-aligned visual actions and task-masked joint attention establish explicit correspondence between controls and visual observations, while progressive cross-domain training enables the reuse of shared visual dynamics priors. The staged training comparison yields a 3.66-point SV Score improvement on the WorldOracle-Core validation set. Furthermore, the gains of 7.17 and 9.01 points on the two Long settings highlight strong long-horizon simulation fidelity, with the separate AKM validation comparison showing a 1.81-point improvement on WorldOracle-Long.

\FloatBarrier

\subsection{Instruction following and state continuity on HTEWorld}
HTEWorld tests whether a simulator can follow successive navigation and manipulation instructions while preserving scene and object states~\citep{lin2026world}. It draws 300 multi-turn trajectories from five held-out episodes per task across ten BEHAVIOR-1K tasks~\citep{behavior2025challenge,li2023behavior}. Table~\ref{tab:hteworld-main} reports EWMScore and its 16 WorldArena metrics~\citep{shang2026worldarena} for our model and baselines including PAN and WEM with Wan2.1 and Wan2.2 backbones~\citep{pan2025model,wan2025models,lin2026world}.

\begin{table}[htbp]
    \centering
    \caption{\textbf{Multi-turn video generation on HTEWorld.} We compute EWMScore as the arithmetic mean of the 16 normalized WorldArena metrics shown below. Baseline scores are as reported by \citet[Table~1]{lin2026world}. Bold indicates the highest score in each column.}
    \label{tab:hteworld-main}
\densetablebodyfont

    \begin{tabular*}{\linewidth}{@{\extracolsep{\fill}}lcccccccccc@{}}
        \toprule
         &  & \multicolumn{3}{c}{\textbf{Visual}} & \multicolumn{3}{c}{\textbf{Motion}} & \multicolumn{3}{c}{\textbf{Consistency}} \\
        \cmidrule(lr){3-5}\cmidrule(lr){6-8}\cmidrule(lr){9-11}
        Method & EWMScore & IQ & AQ & JEPA & DD & Flow & MS & BC & SC & Photo \\
        \midrule
        WoW-7B~\citep{chi2025wow} & 53.44 & 64.72 & 49.74 & 1.30 & 22.76 & 25.49 & 67.74 & 66.86 & 63.06 & 38.08 \\
        Cosmos-Predict 2.5-2B~\citep{nvidia2025cosmospredict} & 54.83 & 64.40 & 50.21 & 1.26 & 24.62 & 27.23 & 69.33 & 71.54 & 66.88 & \textbf{42.53} \\
        Cosmos-Predict 2.5-14B~\citep{nvidia2025cosmospredict} & 55.41 & 62.14 & 50.02 & 1.38 & 29.37 & 32.34 & 71.63 & 73.85 & 68.65 & 35.48 \\
        PAN (Wan2.1)~\citep{pan2025model} & 56.58 & 64.87 & 49.01 & 1.20 & 39.65 & 44.00 & 77.01 & 82.99 & 75.95 & 29.87 \\
        PAN (Wan2.2)~\citep{pan2025model} & 58.40 & 65.48 & 49.00 & 1.70 & 38.14 & 47.43 & 79.47 & 80.24 & 74.79 & 33.15 \\
        WEM (Wan2.1)~\citep{lin2026world} & 60.11 & 65.02 & 49.01 & 1.92 & 38.95 & 47.40 & 82.61 & 88.19 & 81.95 & 34.22 \\
        WEM (Wan2.2)~\citep{lin2026world} & 61.48 & 66.82 & 50.30 & 2.49 & 41.52 & 49.21 & 82.70 & 87.92 & 82.07 & 35.95 \\
        \midrule
        \oursresultrow & \textbf{64.50} & \textbf{69.48} & \textbf{53.02} & \textbf{2.94} & \textbf{45.34} & \textbf{53.40} & \textbf{83.09} & \textbf{90.73} & \textbf{84.61} & 41.58 \\
        \bottomrule
    \end{tabular*}
    \par\medskip
    \begin{tabular*}{\linewidth}{@{\extracolsep{\fill}}lccccccc@{}}
        \toprule
         & \multicolumn{3}{c}{\textbf{3D}} & \multicolumn{3}{c}{\textbf{Control}} & \multicolumn{1}{c}{\textbf{Physics}} \\
        \cmidrule(lr){2-4}\cmidrule(lr){5-7}\cmidrule(lr){8-8}
        Method & DA & TA & Persp & Sem & Act & Inst & Inter \\
        \midrule
        WoW-7B~\citep{chi2025wow} & 82.41 & 28.16 & 95.14 & 86.75 & 3.47 & 78.42 & 80.90 \\
        Cosmos-Predict 2.5-2B~\citep{nvidia2025cosmospredict} & 82.11 & 28.78 & 95.28 & 87.05 & 3.52 & 79.60 & 83.02 \\
        Cosmos-Predict 2.5-14B~\citep{nvidia2025cosmospredict} & 82.60 & 28.81 & 94.40 & 87.46 & 3.55 & 80.20 & 84.70 \\
        PAN (Wan2.1)~\citep{pan2025model} & 79.64 & 26.26 & 95.23 & 86.22 & 3.12 & 69.14 & 81.12 \\
        PAN (Wan2.2)~\citep{pan2025model} & 82.39 & 28.75 & 95.08 & 87.67 & 4.42 & 80.40 & 86.33 \\
        WEM (Wan2.1)~\citep{lin2026world} & 83.69 & 31.91 & 95.33 & 88.49 & 4.02 & 87.72 & 81.32 \\
        WEM (Wan2.2)~\citep{lin2026world} & 84.55 & 34.51 & 97.60 & 90.74 & 4.50 & 82.00 & 90.80 \\
        \midrule
        \oursresultrow & \textbf{89.12} & \textbf{38.41} & \textbf{98.73} & \textbf{93.22} & \textbf{4.95} & \textbf{89.79} & \textbf{93.59} \\
        \bottomrule
    \end{tabular*}
\end{table}

\paragraph{Results.}
As shown in Table~\ref{tab:hteworld-main}, \xsimfull{} achieves an EWMScore of 64.50, surpassing WEM (Wan2.2) by 3.02 points and leading on 15 of 16 metrics. In particular, improvements in instruction following (89.79 vs.\ 82.00) and background consistency (90.73 vs.\ 87.92) highlight its ability to model successive navigation and manipulation behaviors while maintaining scene coherence. Progressive training grounds shared visual dynamics priors in individual and compositional controls, with EWMScore increasing from 60.54 to 64.50 over direct single-stage training. Through the AKM adapters, keyframes retrieved from generated clips complement recent observations with historical scene context.
\FloatBarrier
\subsection{Control fidelity and interaction grounding on WorldSimProbe}
We evaluate four WorldSimProbe tracks on RoboTwin~\citep{co2026worldsimprobe,mu2025robotwin}. T1 measures whether motion changes in the correct direction and magnitude under perturbed controls. T2 replays actions from one task in another task's scene. T3 holds the initial state fixed and varies the control source across experts, human operators, and policies. Both use RMFA to measure arm motion fidelity. T4 tests whether an object stays still when the robot makes no contact.

\begin{table}[htbp]
    \centering
    \caption{\textbf{WorldSimProbe on RoboTwin.} The \href{https://evophys.com/WorldSimProbe/}{official leaderboard} ranks each track separately. T2 and T3 use RMFA. Overall Score is our mean over T1--T4. Bold marks the best result among our model and the six reference baselines.}
    \label{tab:worldsimprobe}
    \tablebodyfont

    \begin{tabular*}{\linewidth}{@{\extracolsep{\fill}}lccccc@{}}
        \toprule
        Method & T1 Calibration & T2 Coverage & T3 Source behavior & T4 Grounding & Overall Score \\
        \midrule
        Cosmos-3-Nano~\citep{nvidia2026cosmos3} & 35.20 & 35.80 & 46.20 & 39.60 & 39.20 \\
        DreamDojo~\citep{gao2026dreamdojo} & 35.20 & 39.30 & 45.70 & 49.00 & 42.30 \\
        BWM~\citep{bwm2026model} & 38.90 & 35.30 & 45.50 & 51.00 & 42.68 \\
        IRASim~\citep{zhu2024irasim} & 49.40 & 46.10 & 49.40 & 56.00 & 50.23 \\
        Ctrl-World~\citep{guo2025ctrlworld} & \textbf{52.40} & 48.80 & 51.10 & \textbf{70.00} & 55.58 \\
        LingBot-VA~\citep{li2026lingbotva} & 48.00 & 62.20 & 64.40 & 53.40 & 57.00 \\
        \midrule
        \oursresultrow & 36.90 & \textbf{79.30} & \textbf{76.67} & 56.63 & \textbf{62.38} \\
        \bottomrule
    \end{tabular*}
\end{table}

\paragraph{Results.}
\xsimfull{} achieves Robot-Masked Flow Alignment (RMFA) scores of 79.30 on RoboTwin T2 and 76.67 on T3, outperforming LingBot-VA by 17.10 and 12.27 points, respectively, among the baselines in Table~\ref{tab:worldsimprobe}. These results demonstrate strong robot motion fidelity across tasks and action sources, including motions atypical of the target task. Our camera-aligned visual action representation and unified video--action modeling encourage correspondence between specified actions and predicted robot motion. Fine-grained control calibration and interaction grounding remain areas for improvement relative to Ctrl-World.
\FloatBarrier
\subsection{Multi-view consistency and task alignment on TriWorldBench}
TriWorldBench~\citep{liu2026triworldbench} evaluates 500 episodes across 50 bimanual manipulation tasks. Given the initial observations, a task description, and a sequence of actions, the simulator predicts synchronized videos from a head camera and two wrist cameras. The head camera captures the workspace. The wrist cameras can reveal contacts occluded in the head view. \emph{Tri-view consistency} tests whether the cameras agree on the active arm, contact events, and object states. \emph{Task alignment} measures whether the predicted interaction follows the instruction and matches the reference task. Table~\ref{tab:triworldbench} reports all six dimensions and the aggregate TWB-Score.

\begin{table}[htbp]
    \centering
    \caption{\textbf{Multi-view simulation on TriWorldBench.} Scores for the selected baselines and \xsimfull{} come from the \href{https://www.triworldbench.com/\#leaderboard}{official leaderboard}. TWB-Score combines 19 metrics across six dimensions. Bold marks the best result in each column among the methods shown. An asterisk ($^{*}$) denotes first place among all 79 submissions.}
    \label{tab:triworldbench}
\tablebodyfont

    \begin{tabular*}{\linewidth}{@{\extracolsep{\fill}}lccccccc@{}}
        \toprule
        Method & \shortstack{Tri-view\\consistency} & \shortstack{Task\\alignment} & \shortstack{Physical/3D\\coherence} & \shortstack{Motion\\quality} & \shortstack{Temporal\\consistency} & \shortstack{Visual\\quality} & TWB-Score \\
        \midrule
        Ctrl-World~\citep{guo2025ctrlworld} & 57.42 & 43.72 & 34.67 & 29.28 & 46.17 & 16.64 & 38.98 \\
        Genie Envisioner~\citep{liao2026genie} & 62.39 & 33.17 & 54.00 & 20.17 & 32.18 & 17.46 & 40.73 \\
        Motus~\citep{bi2026motus} & 66.70 & 49.69 & 34.60 & 24.63 & 26.56 & 16.26 & 42.35 \\
        DreamDojo~\citep{gao2026dreamdojo} & 69.63 & 56.24 & 43.84 & 27.96 & 60.84 & 21.02 & 51.72 \\
        ProWorld~\citep{wang2026proworld} & 74.64 & 64.38 & 51.53 & 36.74 & 38.82 & 24.54 & 53.68 \\
        KineWorld~\citep{song2026kineworld} & 68.61 & 51.03 & \textbf{61.63} & 34.68 & 71.49 & 32.86 & 56.43 \\
        XiaomiAutoWM~\citep{zhou2026xiaomiauto} & 81.28 & 80.68 & 53.97 & 42.29 & 64.06 & 29.07 & 63.94 \\
        XiaomiAutoWM 2.0~\citep{zhu2026xiaomiauto2} & 81.92 & 81.33 & 55.09 & 43.96 & 64.53 & 29.93 & 64.79 \\
        WoVR Plus~\citep{jiang2026wovr} & 82.37 & 82.80 & 57.13 & 43.68 & 64.10 & 31.14 & 65.39 \\
        BWM~\citep{bwm2026model} & 81.87 & 86.05 & 60.40 & 41.29 & 62.81 & 31.42 & 65.54 \\
        Dream4ACT~\citep{zhu2026dream4act} & 81.64 & 84.22 & 61.30 & 41.66 & 64.88 & 31.42 & 65.66 \\
        CausalWM~\citep{xu2026causalwm} & 81.99 & 84.70 & 61.21 & 42.33 & 63.46 & 34.50 & 66.04 \\
        LinearEWM~\citep{yan2026linearewm} & 81.84 & 83.49 & 59.34 & 46.01 & \textbf{73.10} & 33.75 & 67.63 \\
        \midrule
        \oursresultrow & \textbf{87.68}\rlap{$^{*}$} & \textbf{87.65}\rlap{$^{*}$} & 59.23 & \textbf{49.62} & 64.25 & \textbf{37.25} & \textbf{69.66} \\
        \bottomrule
    \end{tabular*}
\end{table}

\paragraph{Results.}
\xsimfull{} ranks first among 79 submissions in tri-view consistency (87.68) and task alignment (87.65), with an overall TWB-Score of 69.66. These results demonstrate that our unified world model can be adapted to multi-view video generation while achieving strong agreement on the same manipulation across head and wrist views. Temporal consistency remains an area for further improvement.
\FloatBarrier

\clearpage
\section{Conclusion}
\label{sec:conclusion}
We presented \xsimfull{}, a unified world model simulator that combines composable visual controls, heterogeneous multi-task learning, and historical visual context to support open-world embodied interaction. Factorized movement and manipulation videos provide a common interface for diverse embodied data, while three specialized experts jointly model their visual consequences. The three-stage training strategy progressively introduces visual, individual-action, and joint-action supervision. AKM extends the temporal context of the resulting simulator by retrieving earlier views of relevant scenes and objects. The resulting simulator achieves the highest SV Score among the compared methods in all five WorldOracle settings. On HTEWorld, it achieves an EWMScore of 64.50 and leads on 15 of the 16 component metrics. On WorldSimProbe, it averages 62.38 across RoboTwin T1--T4 and leads the compared methods in control coverage and source-behavior preservation. On TriWorldBench, it ranks first in tri-view consistency and task alignment and 14th overall (TWB-Score of 69.66). As a learned visual simulator, the model does not enforce exact physical state transitions or guarantee collision-free, executable action trajectories. The simulator provides a basis for generating virtual interaction trajectories and predicting candidate action outcomes for policy planning and evaluation. Validating these downstream uses, as well as transfer to held-out scenes and novel movement--manipulation compositions, remains an important direction for further evaluation.

\FloatBarrier
\par\noindent
\begin{minipage}{\linewidth}
    \vspace{10pt} 
\section{Contributions}
\label{sec:contributions}
Contributors and their roles in the development of \xsimfull{} are listed below.
\vspace{10pt} 
\subsection{Core Contributors}
\noindent\textbf{Shilong Zou} contributed to data preparation, model architecture design, model training, benchmark evaluation, and report writing.

\noindent\textbf{Qinghua Xing} contributed to data preparation, benchmark evaluation, and report writing.

\noindent\textbf{Guoze Sun} contributed to data preparation and the design of the Agentic Keyframe Memory (AKM) module.

\vspace{10pt} 
\subsection{Contributors}
Shilin Zhang, Zeyuan Ding, Yi Zhang, Yuhang Huang, Lingfeng Tan, Junwei Liao, Zebin Huang, Wei Li, Ke Cheng, Han Dong, Yijie Tang

\vspace{10pt}
\subsection{Tech Lead}
Yong Dai, Shilong Zou
\vspace{10pt} 
\subsection{Corresponding Authors}
Jian Tang, Xiaozhu Ju

\end{minipage}

\clearpage
\begingroup
\setlength{\bibsep}{4pt plus 1pt minus 1pt}
\renewcommand{\bibfont}{\interlinepenalty=10000\relax}
\bibliographystyle{ieeenat_fullname}
\bibliography{references}
\endgroup

\end{document}